%% file: main.tex
\pdfoutput=1
\PassOptionsToPackage{table}{xcolor}
\documentclass[10pt,twocolumn,letterpaper]{stanford}
\makeatletter
\renewcommand\authorbreak{\g@addto@macro\authorlist{\\}\global\authorbreaktrue}
\makeatother

\usepackage[pagenumbers]{cvpr}
\input{preamble}

\definecolor{cvprblue}{rgb}{0.21,0.49,0.74}
\definecolor{stanfordblue}{HTML}{006CB8}
\usepackage[pagebackref,breaklinks,colorlinks,allcolors=stanfordblue]{hyperref}
\hypersetup{pdftitle={Listen, Speak, and Move: Controllable Whole-Body Conversational Interaction from Avatars to Humanoids},pdfauthor={David D. Yuan, Juze Zhang, Heng Yu, Ali Sartaz Khan, Nihar Mudigonda, Logan Wang, Yue Zhao, Ehsan Adeli}}

\usepackage{xcolor}
\usepackage{booktabs}
\usepackage{colortbl}
\usepackage{multirow}
\usepackage{caption}
\usepackage{balance}
\usepackage{flushend}
\usepackage{xspace}

\def\confName{CVPR}
\def\confYear{2027}

\newcommand{\name}{\textls[20]{LISMO}}
\newcommand{\spk}{\textsc{speaking}}
\newcommand{\lst}{\textsc{listening}}

\title{Listen, Speak, and Move: Controllable Whole-Body Conversational Interaction from Avatars to Humanoids}
\author[1,2,*]{\text{David D. Yuan}}
\author[1,*]{\text{Juze Zhang}}
\author[1,*]{\text{Heng Yu}}
\author[1]{\text{Ali Sartaz Khan}}
\authorbreak
\author[1]{\text{Nihar Mudigonda}}
\author[1]{\text{Logan Wang}}
\author[1]{\text{Yue Zhao}}
\author[1]{\text{Ehsan Adeli}}
\affiliation[1]{Stanford University}
\affiliation[2]{IntBot Inc.}
\contribution[*]{Equal contribution}

\begin{document}
\crefname{appendix}{Sec.}{Secs.}
\Crefname{appendix}{Section}{Sections}

\abstract{
Speech language models now hold fluent spoken conversations, but speech alone does not determine how an embodied agent should move. Voice largely sets when to move, yet what kind of behavior to produce depends on whether the agent is speaking or listening, and how much to move varies between people. We present \name{}, which gives a frozen voice language model a controllable whole body, on avatars and humanoid robots alike. The agent's and its partner's speech are routed by role into the voice model, and four motion experts for the face, upper body, hands, and lower body attend to it through one-way shared attention; the voice model is unchanged, and instructions it processes reach the body without a separate text encoder. An annotation-free activity level, computed from motion, controls how much each region moves in each role.
Motion is generated in 4\,s chunks of block-causal latents with rectified flow and is never revised once emitted, as required for execution on a robot. On held-out conversations, \name{} more than halves the upper-body velocity Fr\'echet distance of the closest of three released conversational models (6.0 vs.\ 14.0), is the only one whose speaking motion is synchronized with its own speech, and follows a person's activity level when given it ($R^2$ 0.51--0.78 vs.\ at most 0.28 without it). The same motion is retargeted to three humanoid robots and tracked on two, with its activity control preserved.
\par\noindent\textbf{Project page:} \url{https://listen-speak-move.github.io}
}

\maketitle

\section{Introduction}
\label{sec:intro}

Voice language models now hold fluent, low-latency spoken conversations~\cite{defossez2024moshi,zeng2024glm}, and humanoid robots can track diverse human motion~\cite{luo2025sonic,liao2025beyondmimic}. Together, they make it possible to give a conversational agent a body, on a screen or in a room. That body has to do more than gesture along with speech: speakers emphasize and illustrate content with their hands~\cite{bavelas1995gestures,kendon2004gesture}, listeners nod, lean in, and shift their posture to signal engagement~\cite{ng2023text2listen,peng2026dyadit}, and people differ widely in how much they move. Most conversational motion models address part of this, typically speaker gestures or offline dyadic generation, with limited control over the agent's behavior and limited deployment on robots~\cite{nguyen2023gesticulating}.

Speech largely sets \emph{when} a body moves, following prosody, turn structure, and spoken instructions such as stepping back, but it leaves two factors open. First, the conversational role changes the type of behavior: speakers tend to gesture, whereas listeners nod. Second, movement amplitude varies across individuals: in our data, a person's activity in a 4\,s window is predicted by their activity elsewhere in the conversation ($R^2$ up to 0.47) but barely by speech loudness ($R^2\le0.04$), causing audio-only models to collapse to the training average. Controlling both factors is especially important on a humanoid robot sharing physical space with a user, where the application must govern when the robot gestures, how far it reaches, and how it acts on spoken requests without revising already-executed motion. We therefore formulate controllable whole-body conversational motion across the face, upper body, hands, and lower body by taking timing and instructions from speech while exposing role and activity level as explicit controls (\Cref{tab:capabilities}).

\begin{figure*}[t]
\centering
\includegraphics[width=\linewidth]{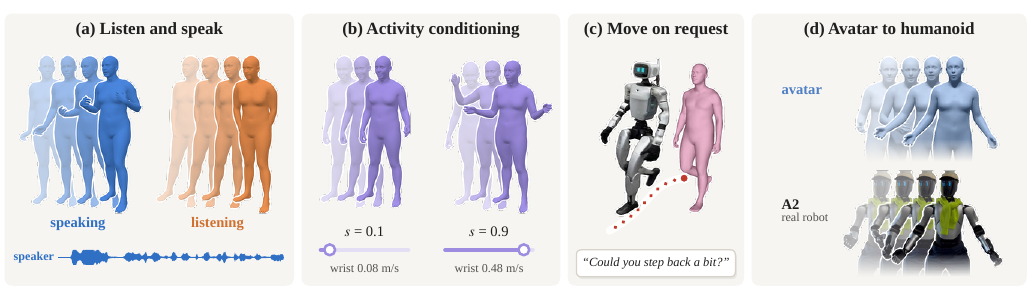}
\captionsetup{hypcap=false}
\captionof{figure}{\textbf{\name{} generates whole-body motion for a conversational agent that listens, speaks, and moves.} (a) Both participants of a held-out conversation over the same 4\,s (poses left to right, darker is later); the listener's model attends to the speaker's microphone track, routed by role. (b) The activity level $s$ changes how much the body moves on the same speech. (c) Spoken instructions guide the agent’s motion through the voice model. (d) The same 1.2\,s of generated motion on the avatar (top) and executed by a real AgiBot A2 (bottom).}
\label{fig:teaser}%
\end{figure*}

\begin{table}[t]
\centering\footnotesize
\setlength{\tabcolsep}{1.1pt}
\begin{tabular}{@{}lcccccc@{}}
\toprule
 & Listen & Whole & Online & Speaks & Control & Robot \\
\midrule
Monologue~\cite{liu24emage,saleem2026livegesture} & -- & \checkmark & $\circ$ & -- & -- & -- \\
Dyadic~\cite{ng2024audio,mughal2024convofusion,peng2026dyadit,ng2026sarah} & \checkmark & $\circ$ & $\circ$ & -- & gaze & -- \\
Text-guided~\cite{chen2024Synerg,llmgesticulator} & -- & $\circ$ & -- & -- & text & -- \\
Voice+body~\cite{zhang2025vibes,miburi,dyaplex,motionomni} & $\circ$ & $\circ$ & $\circ$ & \checkmark & text & -- \\
Robots~\cite{yoon2019robots,zhang2025semantic} & -- & -- & \checkmark & $\circ$ & -- & \checkmark \\
\midrule
\name{} (ours) & \checkmark & \checkmark & \checkmark & \checkmark & \parbox[c]{0.95cm}{\centering\scriptsize role, activity, text} & \checkmark \\
\bottomrule
\end{tabular}
\caption{\textbf{Capabilities of prior work and \name{}.} Listen: also generates listening behavior. Whole: face, hands, and legs. Online: uses no future audio, so it can run in a live conversation. Speaks: the agent also generates its own speech. Control: inputs beyond audio. Robot: shown on a robot. \checkmark: yes; $\circ$: partly, or only some methods in the group; --: no.}
\label{tab:capabilities}
\end{table}

\paragraph{\name{}.}
\name{} (\cref{fig:teaser}) builds on a frozen voice language model. The agent's own speech and its partner's are tokenized separately and routed by the current role into the voice model, so that motion is conditioned on the speech it accompanies or responds to; with the role as an explicit input, one model generates speaking and listening behavior across turns. Four regional motion experts (face, upper body, hands, lower body) attend to the voice model's keys and values at every layer, while the voice model does not attend to motion. The pretrained speech model is therefore unchanged, and instructions it processes reach the motion experts without a separate text encoder. Each region is also conditioned on an activity level computed from the motion itself, per episode and role, which needs no labels and can be set directly or measured on reference motion of a person. Block-causal VAEs and chunked rectified flow generate each 4\,s chunk from completed audio only, and emitted frames are never revised; retargeting and per-robot tracking carry the same motion to three humanoids.

\paragraph{Results.}
Without activity input, generated activity barely follows the person ($R^2\le0.28$); given the person's activity level, \name{} follows it in every region and role ($R^2$ 0.51--0.78), and conditioning the generator outperforms amplifying its output afterward. Against three released conversational models, \name{} more than halves the upper-body velocity Fr\'echet distance of the closest one (6.0 vs.\ 14.0), is the only one whose speaking motion is synchronized with its own speech, and, unlike them, continues from the observed starting pose. Generation is about 5$\times$ faster than playback, and the activity control is preserved after retargeting to three humanoids and tracking on two.

\paragraph{Contributions.}
\begin{itemize}
\item \emph{Formulation.} We show that speech leaves the type and amount of conversational motion underdetermined and model them with an explicit role and an annotation-free activity level.
\item \emph{Model.} \name{} attaches a whole body to a frozen voice language model through role-routed speech and one-way shared attention, and generates chunk-causal motion latents by rectified flow; instructions reach the body through the voice model.
\item \emph{System and evidence.} One model drives an avatar and three humanoids, evaluated against released models on realism, synchronization, role behavior, and per-person activity.
\end{itemize}

\section{Related Work}
\label{sec:related}

\paragraph{Listening and speaking.}
Speech-driven gesture synthesis has progressed from speaker-specific models~\cite{ginosar2019gestures} to holistic body, hand, and face generation~\cite{liu22beat,yi23generating,liu24emage, ng2022learning,zhou2022responsive, lee2019talking,qi2025co} with masked modeling, diffusion, and flow matching~\cite{alexanderson2023listen,mughal2024convofusion,liu2025gesturelsm,chen2025language,chen2025motion,liu2026gesturefar}; on BEAT2~\cite{liu24emage}, realism is close to saturation while alignment with speech remains open~\cite{nagy2025reliable}. Audio-driven faces reach production quality~\cite{sun2024diffposetalk,chu2025artalk,nvidia2025audio2face}. Dyadic methods add the partner's audio to produce listener feedback, in 3D~\cite{ng2023text2listen,ng2024audio,mughal2024convofusion,agrawal2025seamless,peng2026dyadit} and in video~\cite{zhu2025infp,chu2025unils}, mostly offline. Streaming models generate the speaker~\cite{saleem2026livegesture,zhang2026streamtalk} or, in SARAH~\cite{ng2026sarah}, a full-body agent that listens and turns toward a moving user in real time. DualTalk~\cite{peng2025dualtalk} and AV-Flow~\cite{chatziagapi2025av} switch one head model between speaking and listening. \name{} also generates both roles causally, with the role as an explicit input, an activity control, and a voice model through which the agent speaks.

\paragraph{Voice models with bodies.}
Spoken dialogue models converse end to end~\cite{du2024cosyvoice,defossez2024moshi,zeng2024glm,Qwen2.5-Omni,huang2025step}, and embodied agents often cascade them into a separate behavior generator~\cite{cai2025towards,zhang2026proact,peng2026dyadit, lim2026faceplex}. SOLAMI~\cite{jiang2025solami}, LoM~\cite{chen2025language}, ViBES~\cite{zhang2025vibes}, and U-Mind~\cite{umind} model speech and motion in one network, Motion-Omni~\cite{motionomni} generates speech with the speaker's face and whole body, and ELLSA~\cite{ellsa} extends a full-duplex model to robot actions. MIBURI~\cite{miburi} generates gestures causally from a full-duplex speech model's tokens and suppresses them when the agent is silent. Closest to us, DyaPlex~\cite{dyaplex} attaches body motion to a frozen full-duplex speech model and also listens, observing the partner's motion. \name{} likewise keeps the voice model frozen and adds role and activity controls, instructions through the voice model, causal face and whole-body latents, and deployment on three humanoids.

\paragraph{Controlling conversational motion.}
Embodied conversational agents have long exposed expressivity parameters such as overall activation~\cite{greta}. Learned models condition on motion statistics such as hand height and speed~\cite{alexanderson2020style}, style examples~\cite{ghorbani2023zeroeggs,chen2025motion}, guidance strength~\cite{alexanderson2023listen}, text prompts with per-part control~\cite{gesturediffuclip,chen2024Synerg,llmgesticulator}, facial expressivity~\cite{agrawal2025seamless}, eye contact~\cite{ng2026sarah}, or personality~\cite{peng2026dyadit}. \name{} instead conditions on the conversational role and on an activity level computed from the motion itself, without labels or text prompts. Text-to-motion models follow instructions~\cite{jiang2023motiongpt,guo2024momask,hymotion2025}, also from causal latents~\cite{xiao2025motionstreamer}; \name{} instead receives instructions through the voice model used for conversation.

\paragraph{Conversational humanoids.}
Motion tracking, retargeting, and sim-to-real transfer~\cite{peng2018deepmimic,peng2022ase,liao2025beyondmimic,chen2025gmt,luo2025sonic,araujo2025retargeting,he2025asap,ze2025twist} let humanoids follow diverse human motion, and vision-language-action models give them open-ended skills~\cite{bjorck2025gr00t,team2025gemini,xue2025leverb,xie2026textop}. Social robots generate co-speech gestures, mostly for the upper body of a single platform~\cite{yoon2019robots,nguyen2023gesticulating,zhang2026proact, li2026echo, wang2026robogesture, ding2026gestadapt, liang2026physdrift, cheng2024expressive, salem2012generation}, and recent work drives a Unitree G1 with retrieved speaker gestures and a whole-body tracker~\cite{zhang2025semantic}. We also use trackers as the robot interface; our focus is the conversational motion they execute, generated for both roles with explicit controls and without revising emitted frames.

\section{Method}
\label{sec:method}

\begin{figure*}[t]
\centering
\includegraphics[width=0.82\textwidth,trim=126.3 82.8 66.8 84.9,clip]{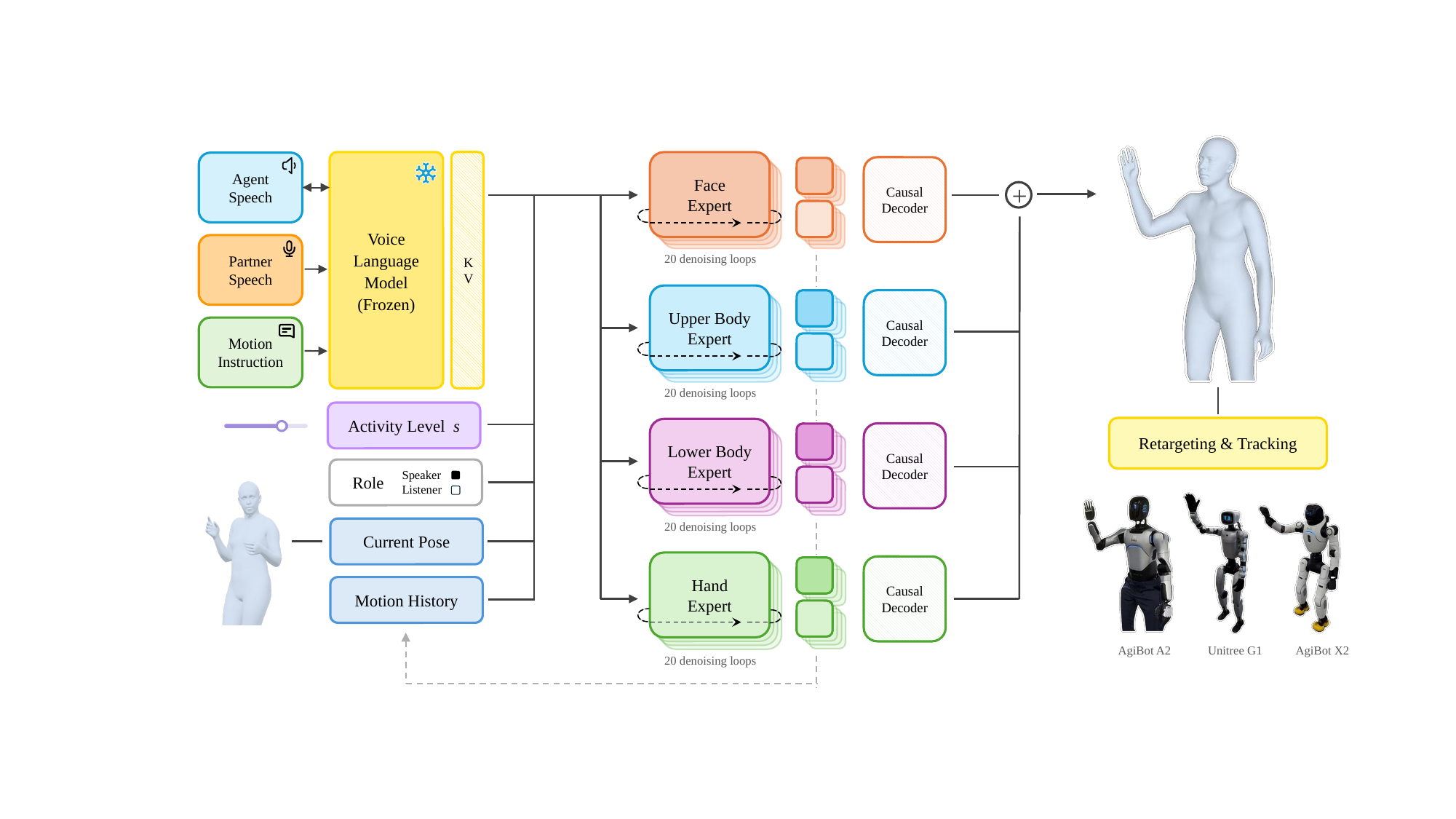}
\caption{\textbf{Overview of \name{}.} Agent and partner speech are tokenized at 12.5\,Hz and routed by the current role into a frozen 0.5B voice language model alongside motion instructions (left). At every layer, four 184M regional motion experts attend one-way to the voice model's keys and values (\texttt{KV}), and, conditioned on activity level $s$, role, boundary pose, and motion history, independently denoise 4\,s blocks (25 latents at 6.25\,Hz) in 20 rectified-flow steps (center). Block-causal decoders emit 25\,fps motion without revising previous frames to drive an avatar or three humanoids via GMR retargeting and RL tracking (right).}
\label{fig:overview}
\end{figure*}

\name{} (\cref{fig:overview}) generates an agent's whole-body motion from the audio of a conversation in 4\,s chunks. \Cref{sec:formulation} defines roles and speech routing; \cref{sec:cvae,sec:backbone,sec:flow} describe the motion representation, the motion experts, and the training objective; \cref{sec:conditioning,sec:data} cover the control inputs and training data; and \cref{sec:system} describes the runtime on avatars and robots.

\subsection{Roles and speech routing}
\label{sec:formulation}

We take the perspective of one participant, the agent. Its input is two synchronized audio tracks: its own speech, which the voice model generates at deployment (\cref{sec:backbone}), and everyone else's speech, from a microphone.

\paragraph{Roles.}
A causal turn rule on voice activity assigns the agent's role: its own speech sets \spk{}, and others' speech and mutual silence set \lst{}. Because the rule only looks backward, it runs unchanged at deployment. Overlapping speech is excluded from training.

\paragraph{Role-routed speech.}
The two tracks are tokenized independently at 12.5\,Hz~\cite{zeng2024glm}, each with its own history. The voice model receives the agent's own tokens while the agent speaks, and the partner's tokens while it listens. Motion is thus conditioned on the speech it accompanies or responds to, in the same representation in both roles; one model serves both, and its motion history continues across turns.

\paragraph{Chunked generation.}
Time is divided into 4\,s chunks. For body region $p$ (\cref{sec:cvae}), chunk $k$ is a block $Z^p_k$ of 25 continuous latents, and generation factorizes over chunks:
\begin{equation}
\begin{aligned}
&p_{\theta_p}\!\big(Z^p_{1:K}\mid A,R,S^p,q^p_0\big)\\
&\quad=\prod_{k=1}^{K}p_{\theta_p}\!\big(Z^p_k\mid C_k(A),H^p_{<k},q^p_k,R_k,S^p_k\big).
\end{aligned}
\label{eq:factorization}
\end{equation}
Here $A$ is the routed speech of the conversation, $R$ the role timeline, $S^p$ the activity control of region $p$ (\cref{sec:conditioning}), $q_0^p$ the starting pose, $K$ the number of chunks, and $\theta_p$ the parameters of the region's motion expert. $C_k(A)$ denotes the keys and values of the frozen speech transformer for the speech up to the end of chunk $k$, $H^p_{<k}$ a bounded window of past motion, $q_k^p$ the pose at the chunk boundary, and $R_k$, $S_k^p$ the role timeline and activity control within the chunk. Past motion and boundary poses come from data in training and from the model's own output at inference.

\subsection{Whole-body motion representation}
\label{sec:cvae}

The body is divided into four non-overlapping regions: the face (jaw and 100 FLAME~\cite{FLAME:SiggraphAsia2017} coefficients), the upper body (13 joints from spine to wrists), the hands (30 finger joints), and the lower body (8 leg joints, pelvis orientation, and root velocity), with joints as parent-local SMPL-X~\cite{SMPL-X:2019} rotations in 6D~\cite{zhou2019continuity} at 25\,fps. Generating the root velocity with the joints lets the lower body shift weight, step, and walk. Each region has its own generator (\cref{tab:regions}), and the regions share the audio clock, role timeline, and chunk boundaries.

\paragraph{Causal VAE.}
Each region has a convolutional VAE built from causal convolutions that compresses time $4\times$, from 25\,fps to 6.25 latents/s; a 4\,s chunk is 100 frames and 25 latents. Encoding and decoding are \emph{block-causal}:
\begin{equation}
\begin{aligned}
z_j&=\mathcal{E}\big(x_{0:4j+3}\big),\\
\hat{x}_{4j+r}&=\mathcal{D}_r\big(z_{\le j}\big),\quad r\in\{0,\dots,3\},
\end{aligned}
\label{eq:cvae}
\end{equation}
where $x_t$ is the pose of the region at frame $t$, $z_j$ its $j$-th latent, $\mathcal{E}$ the encoder, which returns the posterior mean, $x_{0:4j+3}$ the frames $0$ to $4j+3$, and $\mathcal{D}_r$ the decoder output for the $r$-th of the four frames of a latent. Each latent thus encodes its own four frames given the past, and no decoded frame depends on a later latent. After training, the VAEs are frozen and their posterior means serve as generation targets, without quantization. The body VAEs need no speech and are trained on a wider motion mix: BEAT2~\cite{liu24emage} (30\%), BONES-SEED~\cite{bones2026seed} (25\%), AMASS~\cite{AMASS:ICCV:2019} (20\%), all Embody3D~\cite{mclean2025embody} captures (20\%), and Seamless Interaction~\cite{agrawal2025seamless} (5\%); the face VAE is trained on WebTalk~\cite{zhang2025vibes}.

At inference the decoder keeps the latents it has produced, decodes them with each new block, and emits only the new frames. It does not wait for future latents, restart at chunk boundaries, or revise frames already emitted.

\subsection{Motion experts on a frozen voice model}
\label{sec:backbone}

\paragraph{Motion experts.}
Following ViBES~\cite{zhang2025vibes}, we use GLM-4-Voice~\cite{zeng2024glm} as the voice model. Because the original 9B-parameter model is too large for fast inference, particularly on a robot, we distill it into a 0.5B model with on-policy distillation~\cite{agarwal2024policy} and freeze the distilled speech transformer. For each region, a dedicated motion expert matches the speech transformer in depth (24 layers) but uses half its hidden dimension (512 vs.\ 1024), with about 184M trainable parameters. Each expert projects into the attention space of the speech transformer~\cite{gqa}, while normalization, projections, and feed-forward layers stay expert-specific~\cite{liang2024mixture,esser2024scaling}.

\paragraph{One-way shared attention.}
At each layer the frozen speech transformer computes its keys and values $K_s,V_s$. The motion expert then attends to both speech and motion:
\begin{equation}
\mathrm{Attn}\big(Q_m,\,[K_s;K_m],\,[V_s;V_m];\,M\big),
\label{eq:attn}
\end{equation}
where $Q_m,K_m,V_m$ are the queries, keys, and values of the motion tokens, $[\,\cdot\,;\cdot\,]$ concatenates along the sequence, and $M$ is the attention mask. Because speech positions do not attend to motion, the voice model's outputs are identical with and without the motion experts.

Within a region, tokens are ordered as past motion, committed speech context, and current motion. The mask $M$ is \emph{chunk-causal}: the 25 current motion tokens attend to one another and to the speech context of the completed chunk, and past motion never attends to later chunks. Each motion position spans two speech positions, which aligns the 6.25\,Hz and 12.5\,Hz clocks with fractional positions~\cite{zhang2025vibes}.

\paragraph{Generated speech.}
When the voice model generates the agent's reply, the motion experts attend to the resulting speech tokens through the same frozen layers, and the reply itself is unaffected by motion.

\subsection{Rectified-flow generation}
\label{sec:flow}

Let $z_0=Z_k^p$ be the VAE posterior means of the current block, and write $C,H,q,R,S$ for its conditions in \cref{eq:factorization}, dropping the indices $k$ and $p$. We train with rectified flow~\cite{rectifiedflow,flowmatching}. With noise $\epsilon\sim\mathcal{N}(0,I)$ and a logit-normal noise level $\sigma\in(0,1)$~\cite{esser2024scaling},
\begin{equation}
\begin{gathered}
z_\sigma=(1-\sigma)\,z_0+\sigma\,\epsilon,\qquad v^*=\epsilon-z_0,\\
\mathcal{L}_{\text{flow}}=\mathbb{E}\big[\,\overline{\|v_\theta(z_\sigma,\sigma;\,C,H,q,R,S)-v^*\|^2}\,\big],
\end{gathered}
\label{eq:flow}
\end{equation}
where $z_\sigma$ is the noised block, $v^*$ the target velocity, and $\overline{\|\cdot\|^2}$ the squared error averaged over observed entries. The velocity predictor $v_\theta$ is the motion expert itself, which denoises all 25 latents of a chunk jointly with one 184M forward pass per integration step. We use 20 Euler steps.

During training, the audio condition is dropped for about 15\% of samples, which enables classifier-free guidance~\cite{cfg} at inference: $v=v_\varnothing+w\,(v_\text{audio}-v_\varnothing)$, where $v_\text{audio}$ and $v_\varnothing$ are the predictions with and without audio and $w$ is the guidance scale.

\subsection{Control}
\label{sec:conditioning}

Besides speech, each region receives the role and an activity level; instructions arrive through the voice model.

\paragraph{Role.}
The role enters each region as a one-hot vector at 6.25\,Hz and can change within a chunk. Because it is an input rather than a switch between separate models, motion history carries across turn changes, and the role can be set by the application instead of the turn rule. In contrast to gating gestures with a speaking classifier~\cite{miburi}, we train listening as a behavior of its own. The pose at the chunk boundary is a further numerical input.

\paragraph{Activity.}
Because activity levels vary between people and are largely not predicted by speech (\cref{sec:exp_control}), we condition each region on one activity value per episode and role. The value is computed from the motion itself, so any motion dataset can be scored without manual labels, and it carries no identity.

The raw score measures how far each joint's local rotation strays from its mean, weighted by fixed anatomy:
\begin{equation}
E(T)=\sqrt{\tfrac12\sum_j w_j\,\tfrac{1}{|T|}\textstyle\sum_{t\in T}\big\|R_{tj}-\bar{R}_j\big\|_F^2},
\label{eq:excursion}
\end{equation}
where $R_{tj}$ is the local rotation of joint $j$ at frame $t$, $\bar R_j$ its mean over the frames $T$, and $w_j$ a fixed weight derived from the joint's attached body surface.
The episode score averages disjoint 4\,s cells, excluding root motion (FLAME landmark speed is used instead for the face), and is mapped to $[0,1]$ on a log scale anchored at the training median (0.5) and 99th percentile (1) (\cref{sec:impl_activity}). Each region has two controls, $s_{\text{spk}}$ and $s_{\text{non-spk}}$; at each token, the one selected by the role enters through a linear projection. At inference the user sets these values: one value for the whole body, or one per region and role. For comparison, we train the same architecture without the activity input.

\paragraph{Language.}
Because the motion experts attend to the voice model's states, an instruction in the voice model's prompt or spoken by the user, such as ``walk to the window'', reaches them without a separate text encoder. To learn to follow instructions, the experts are also trained on text-annotated motion (HumanML3D~\cite{guo2022generating} on AMASS~\cite{AMASS:ICCV:2019}). The voice model turns each description into a spoken request and generates the agent's spoken reply, which the motion accompanies.

\subsection{Data and training}
\label{sec:data}

Body regions are trained on BEAT2 (40\%), Seamless Interaction (25\%), and Embody3D (35\%: daily life 10\%, dyadic 10\%, multi-person 15\%), sampled with fixed probabilities, with instruction pairs (\cref{sec:conditioning}) mixed in. Seamless covers dyadic, mostly seated conversation, Embody3D standing full-body conversation, and BEAT2 full-body co-speech gestures. The face is trained on WebTalk~\cite{zhang2025vibes}, which contains only speaking, extended with Seamless Interaction episodes that add listening. Each conversation yields examples from a chosen participant's perspective (\cref{sec:formulation}), as 4\,s windows that may cross role changes, with missing features masked. Each regional generator is trained with \cref{eq:flow} only; the tokenizer, speech transformer, and VAE stay frozen.
We augment with a shared audio--motion tempo change ($0.5$--$2\times$, recomputing activity and roles), audio perturbations, and left--right reflection~\cite{alexanderson2020style}, and vary the motion history the model sees (full, last two latents, or none); \cref{sec:impl_training} lists the settings.

\subsection{Runtime on avatars and humanoids}
\label{sec:system}

\paragraph{Rollout.}
For each 4\,s chunk, the speech tokenizer encodes the previous and current 4\,s of each track and appends only the new codes, so speech codes are never revised; the voice model reads 50 past and 50 current codes of the routed speech. Each region samples 25 latents with 20 Euler steps, conditioned on its last 10 latents (40 frames) re-encoded from its own output, and decodes them with the retained prefix into 100 frames, which then become history. The decoder discards the frames it reconstructs for the history, so emitted motion is never revised, and no smoothing is applied. Because no later audio is used, generation is causal at the granularity of completed chunks: listening motion responds to each completed chunk of the partner's speech, and a reply's first 4\,s of speech are generated before playback (latency in \cref{sec:exp_deploy}).

\paragraph{Humanoid runtime.}
On a robot, the turn rule monitors the microphone and the agent's own speech, each chunk is generated in under 4\,s, and a scheduler releases audio and motion on a common clock. Motion is retargeted with GMR~\cite{araujo2025retargeting} and tracked by a per-robot policy: the released SONIC~\cite{luo2025sonic} on the Unitree G1, a SONIC policy that we retrain with SuperMimic~\cite{liao2026supermimic} on the AgiBot X2, and a tracker that we train by reinforcement learning on the AgiBot A2~\cite{peng2018deepmimic,liao2025beyondmimic}. Adding a robot requires a retargeting configuration and a tracking policy for it; the motion model and its controls are unchanged.

\begin{figure*}[t]
\centering
\includegraphics[width=\textwidth]{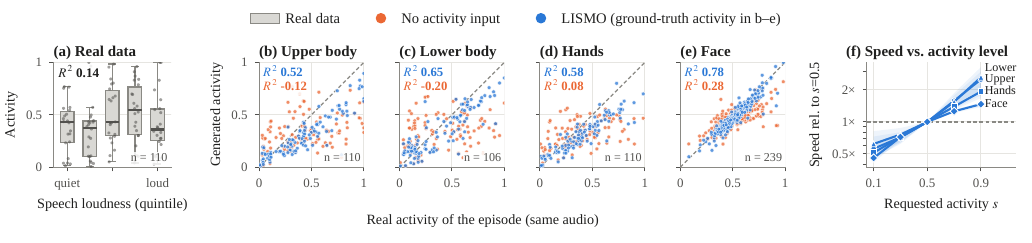}
\caption{\textbf{Speech predicts little of how much a person moves.} (a) Real upper-body activity while speaking varies widely at every loudness ($R^2$ from loudness, pitch, and tempo). (b--e) Real vs.\ generated activity per episode on the same audio, without activity input and with ground-truth activity (prediction $R^2$; $n$: episodes). (f) Motion speed relative to $s{=}0.5$ (median, interquartile range).}
\label{fig:control}
\end{figure*}

\section{Experiments}
\label{sec:experiments}

We compare \name{} with released conversational models (\cref{sec:exp_dyadic}) and then evaluate speech timing, role behavior, and the activity control (\cref{sec:exp_control}), whole-body motion and instructions (\cref{sec:exp_body}), continuity, robustness, and the VAEs (\cref{sec:exp_ablation}), and deployment on humanoids (\cref{sec:exp_deploy}).

\subsection{Setup}
\label{sec:exp_setup}

\paragraph{Data and protocol.}
We evaluate on held-out recordings from five sources: BEAT2 monologues, Embody3D daily-life, dyadic, and multi-person conversations, and Seamless Interaction, plus held-out WebTalk for the face. A fixed random 10\% of test recordings yields 534 spans for the upper body and hands, 526 for the lower body, and 239 face episodes. Every result is a free-running rollout from the recorded starting pose. We use 20 Euler steps, no audio guidance, and seeds 42 and 99; 95\% intervals bootstrap recordings within each source (500 replicates). BEAT2 co-speech results follow the speaker-2 protocol of EMAGE~\cite{liu24emage}, and instruction following uses Converse3D~\cite{zhang2025vibes}.

We evaluate four settings of the activity input. \emph{None} uses the same architecture trained without it. \emph{Sampled} draws $s$ from a random training episode of the same source. \emph{Ground truth} uses the activity of the evaluated motion itself (privileged); \emph{reference} measures it on other parts of the same conversation, as a user would from a reference clip.

\paragraph{Metrics.}
We measure realism by Fr\'echet distance~\cite{heusel2017gans} on training-standardized pose (FD$_g$) and velocity (FD$_k$) features and by diversity, per region and source; to compare across skeletons, we also compute it on pairwise bone directions fitted on training data (FD$^{\text{BA}}$). \emph{Activity tracking} is the $R^2$ of real activity predicted from generated activity per episode on the same audio, and \emph{per-person activity error} is their mean absolute difference. \emph{Motion speed} of the wrists, fingers, legs, and face, which the activity score does not measure, verifies the control. \emph{Sync}, following SyncNet's mismatched-audio test~\cite{chung2016out}, is the correlation of motion speed with the agent's own speech envelope minus that with other same-source speech (best lag within 0.5\,s, $\times100$). \emph{Seams} are jerk at chunk boundaries (BJ) and role switches (TJ) relative to jerk elsewhere. \Cref{sec:protocol} gives the definitions in full.
On BEAT2 we report FGD~\cite{yoon2020speech}, beat consistency (BC)~\cite{li2021aistpp}, and diversity. For instructions we report R-Precision@1~\cite{guo2022generating}, averaged over motion requests and conversational turns and on conversational turns alone, and FID, both from ViBES's question-to-motion evaluator~\cite{zhang2025vibes}.

\paragraph{Baselines.}
We run the released ConvoFusion~\cite{mughal2024convofusion}, Audio2Photoreal~\cite{ng2024audio} (body), and MIBURI~\cite{miburi} on the same spans and seeds with their authors' code and settings (\cref{tab:baselines}); the first two generate offline with future audio, and MIBURI incrementally from the agent's own audio and transcript. Their outputs are resampled to 25\,Hz and mapped to the bones of FD$^{\text{BA}}$ by named joints. DyaDiT~\cite{peng2026dyadit} and DyaPlex~\cite{dyaplex} have no released checkpoints. For instruction following we compare with text-to-motion models~\cite{jiang2023motiongpt,guo2024momask} given the instruction as text, and with ViBES~\cite{zhang2025vibes}.

\begin{table*}[t]
\centering\footnotesize
\setlength{\tabcolsep}{4pt}
\begin{tabular}{@{}p{0.14\textwidth}p{0.27\textwidth}p{0.3\textwidth}cc@{}}
\toprule
Method & Released model & Inputs and windows & Start pose & Memory \\
\midrule
ConvoFusion~\cite{mughal2024convofusion} & diffusion and VAE checkpoints, 1000 steps, guidance 7.5, fixed identity & own audio, transcripts of both tracks; offline, 5.12\,s windows & -- & -- \\
Audio2Photoreal~\cite{ng2024audio} & body model, 500 steps, guidance 2 & audio of both tracks; offline, windows up to 20\,s at 30\,Hz & -- & -- \\
MIBURI~\cite{miburi} & released streaming model, fixed speaker & own audio and transcript; incremental & -- & \checkmark \\
\midrule
\name{} & this work & routed speech of both tracks, role, activity; streaming, 4\,s chunks & \checkmark & \checkmark \\
\bottomrule
\end{tabular}
\caption{\textbf{Released baselines}, run with their authors' code and settings (Audio2Photoreal: audio-driven path) on the same spans and seeds. Start pose: continues from the observed body. Memory: each window or chunk continues from the motion before it.}
\label{tab:baselines}
\end{table*}

\begin{figure*}[t]
\centering
\includegraphics[width=\textwidth]{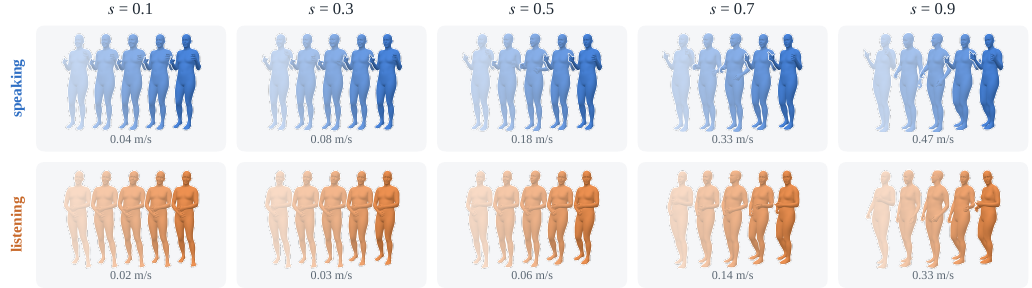}
\caption{\textbf{Speaking and listening at five activity levels.} Each row: one held-out utterance, spoken (top) or heard (bottom), from one starting pose with the same noise at every $s$; poses over 4\,s, darker is later; numbers: mean wrist speed.}
\label{fig:qual}
\end{figure*}

\subsection{Comparison with released models}
\label{sec:exp_dyadic}

\begin{table}[t]
\centering\footnotesize
\setlength{\tabcolsep}{2.6pt}
\begin{tabular}{@{}lcccccc@{}}
\toprule
& \multicolumn{2}{c}{All} & \multicolumn{2}{c}{Listening} & Timing & Activity \\
\cmidrule(lr){2-3}\cmidrule(lr){4-5}\cmidrule(lr){6-6}\cmidrule(lr){7-7}
Method & Up. & Low. & Up. & Low. & sync$\uparrow$ & error$\downarrow$ \\
\midrule
Real motion & -- & -- & -- & -- & 3.8 & -- \\
\midrule
ConvoFusion$^{\ast}$~\cite{mughal2024convofusion} & 18.7 & 22.4 & 8.1 & 26.6 & $-$0.7 & 0.21 \\
Audio2Photoreal$^{\ast}$~\cite{ng2024audio} & 14.0 & 19.7 & 21.7 & 20.1 & 1.2 & 0.22 \\
MIBURI~\cite{miburi} & 18.1 & 8.1 & 10.0 & 13.3 & $-$1.9 & 0.23 \\
\midrule
\multicolumn{7}{@{}l}{\emph{\name{}, activity input:}} \\
\quad none & 6.6 & \textbf{6.4} & \textbf{4.4} & \textbf{7.3} & 1.7 & \textbf{0.18} \\
\quad sampled & \textbf{6.0} & 6.5 & 7.2 & 9.2 & \textbf{3.0} & 0.20 \\
\quad ground truth$^{\dagger}$ & 5.8 & 5.3 & 6.5 & 8.1 & 2.5 & 0.12 \\
\bottomrule
\end{tabular}
\caption{\textbf{Comparison with released conversational models.} All, Listening: FD$^{\text{BA}}_k\!\downarrow$, geometric mean over sources. Timing: sync score of the upper body. Activity: per-person activity error, upper and lower body, in one bone-angle space for all methods. $^\ast$Offline. $^\dagger$Privileged. Bold: best non-privileged.}
\label{tab:dyadic}
\end{table}

\Cref{tab:dyadic} compares \name{} with ConvoFusion, Audio2Photoreal, and MIBURI on the same spans. 
With sampled activity, \name{} more than halves the
upper-body $\mathrm{FD}_k^{\mathrm{BA}}$ of the closest
baseline ($6.0$ vs.\ $14.0$) and lowers the lower-body
distance ($6.5$ vs.\ $8.1$). Per source
(\cref{tab:per_source}), it beats every baseline in
7 of 9 columns with sampled activity and in 8 of 9
without activity input (6 of 7 listening-only columns);
without activity input, listening motion concentrates
closer to the source mean, lowering listening upper-body
$\mathrm{FD}_k^{\mathrm{BA}}$ ($4.4$ vs.\ $9.2$
sampled), whereas activity conditioning trades a small
marginal-distribution shift for per-person control. Only
\name{}'s speaking motion has a sync score with intervals
above zero ($3.0$ sampled, $1.7$ without activity; real
$3.8$), while baselines score $-1.9$ to $1.2$. All
released models have a higher per-person activity error
than \name{} ($0.21$--$0.23$ vs.\ $0.18$ without activity
and $0.20$ sampled), and ground-truth activity lowers it
to $0.12$.

\begin{table*}[t]
\centering\footnotesize
\setlength{\tabcolsep}{4.3pt}
\begin{tabular}{@{}lcccccccccccc@{}}
\toprule
& & \multicolumn{5}{c}{Upper body} & \multicolumn{4}{c}{Lower body} & \multicolumn{2}{c}{Avg.\ rank$\downarrow$} \\
\cmidrule(lr){3-7}\cmidrule(lr){8-11}\cmidrule(l){12-13}
Method & Online & BEAT2 & Daily & Dyadic & Multi & Seamless & BEAT2 & Daily & Dyadic & Multi & All & Listening \\
\midrule
ConvoFusion~\cite{mughal2024convofusion} &  & 24.2 & 26.9 & 27.6 & 16.4 & 7.7 & 14.0 & 27.7 & 51.1 & 12.6 & 4.4 & 4.0 \\
Audio2Photoreal~\cite{ng2024audio} &  & 18.0 & 11.8 & 12.5 & 8.5 & 23.8 & 16.5 & 21.0 & 42.3 & 10.2 & 3.9 & 4.4 \\
MIBURI~\cite{miburi} & \checkmark & 14.3 & \underline{6.9} & 27.7 & 21.3 & 33.5 & \textbf{1.7} & 10.8 & 26.8 & 8.6 & 3.3 & 3.1 \\
\midrule
\name{}, no activity input & \checkmark & \underline{13.9} & \textbf{4.2} & \underline{9.8} & \textbf{3.0} & \underline{7.4} & 7.2 & \textbf{3.8} & \textbf{19.0} & \underline{3.3} & \textbf{1.7} & \textbf{1.3} \\
\name{}, sampled $s$ & \checkmark & \textbf{4.1} & 7.5 & \textbf{9.3} & \underline{4.2} & \textbf{6.7} & \underline{3.6} & \underline{8.2} & \underline{19.5} & \textbf{3.1} & \textbf{1.7} & \underline{2.1} \\
\textcolor{gray}{\name{}, ground-truth $s$ (privileged)} & \textcolor{gray}{\checkmark} & \textcolor{gray}{4.7} & \textcolor{gray}{5.1} & \textcolor{gray}{9.1} & \textcolor{gray}{4.4} & \textcolor{gray}{6.8} & \textcolor{gray}{2.4} & \textcolor{gray}{4.3} & \textcolor{gray}{16.8} & \textcolor{gray}{4.3} & \textcolor{gray}{--} & \textcolor{gray}{--} \\
\bottomrule
\end{tabular}
\caption{\textbf{Per-source FD$^{\text{BA}}_k$} against released conversational models (all segments, two seeds). Daily, Dyadic, Multi: Embody3D sources; Seamless has no lower body. \textbf{Bold}, \underline{underline}: best and second-best non-privileged row. Avg.\ rank over the nine columns (All) and the seven listening-only columns (Listening).}
\label{tab:per_source}
\end{table*}

\begin{figure*}[t]
\centering
\includegraphics[width=\textwidth]{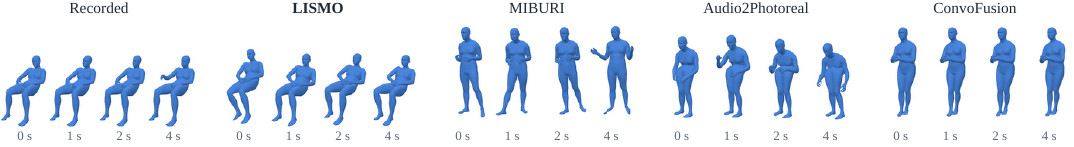}
\caption{\textbf{Continuing from the current pose.} A held-out span that starts seated, at 0, 1, 2, and 4\,s. \name{} continues from the recorded body; the baselines start from their own default posture. ConvoFusion and Audio2Photoreal output joint positions and are shown by their bone directions.}
\label{fig:startpose}
\end{figure*}

\paragraph{Continuing from the current pose.}
Of the 526 evaluation spans with lower-body motion, 36\% start seated, bent, or lying. \name{} conditions its first chunk on the observed starting pose (\cref{eq:factorization}) and each later chunk on its own last 10 latents; the released baselines take no observed pose (\cref{tab:baselines}). On the 176 seated spans (5 recordings), \name{}'s first frame is 0.30 (upper body) and 0.20 (lower body) from the recorded start in bone-cosine RMS (\cref{sec:protocol}), against 0.35--0.48 and 0.53--0.62 for the baselines. Over the first 4\,s, \name{}'s knee and trunk--thigh angles move 9--15$^\circ$ from their start, against 60--81$^\circ$ for the baselines, which leave the seated posture (\cref{fig:startpose}); in real motion they move 1.6--2.8$^\circ$.

\subsection{Timing, role, and activity}
\label{sec:exp_control}

\paragraph{Timing.}
While speaking, \name{}'s motion is synchronized with its own speech, as real motion is: sync is 3.0 for the upper body (real 3.8), 2.0 for the hands (3.8), and 14.0 for the face (17.7), with 95\% intervals above zero at both seeds; the lower body scores 1.4 (real 1.2). Activity input does not reduce synchronization (\cref{tab:dyadic}).

\paragraph{Activity.}
On held-out real data, loudness, pitch spread, and tempo explain at most $R^2{=}0.39$ of an episode's activity in any region and role (0.14 for upper-body speaking; \cref{fig:control}a), and without activity input, generated activity barely follows the real person's ($R^2$ $-0.20$ to $0.28$; \cref{fig:control}b--e). With ground-truth activity, \name{} follows the person in every region and role ($R^2$ 0.51--0.78, with 95\% intervals above the model without it in every row), and overall realism improves (\cref{tab:dyadic}). Per person, the activity error is 0.183 without activity input, 0.135 with reference activity, and 0.121 with ground-truth activity (86 episodes, 37 recordings), so reference activity, measured on other parts of the same conversation, closes three quarters of the gap.

\begin{figure*}[t]
\centering
\includegraphics[width=\textwidth]{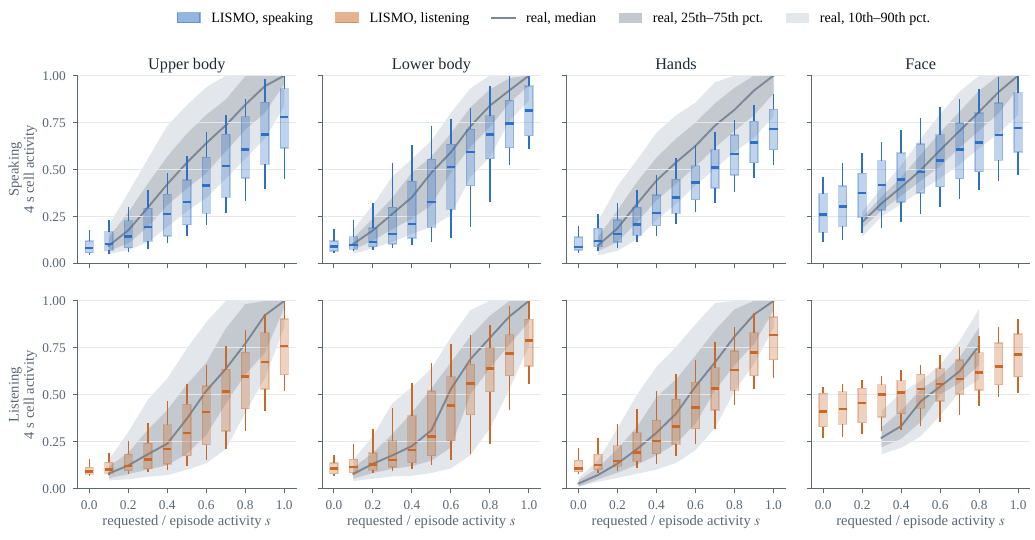}
\caption{\textbf{Generated vs.\ real activity of 4\,s cells}, speaking (top) and listening (bottom). Boxes: \name{} at each $s$ on the same speech (80 windows, two seeds; box 25th--75th, whiskers 10th--90th percentile, bar median). Gray: real training cells of one role, grouped by their episode's label in bins of 0.1 (episodes weighted equally; bins with at least 20 episodes). Values on each role's $[0,1]$ scale (\cref{tab:anchors}).}
\label{fig:dose}
\end{figure*}

\paragraph{Range and consistency.}
Sweeping $s$ from 0.1 to 0.9 changes motion monotonically in 245 of 246 curves, and motion speed grows 3.3--5.3$\times$ (\cref{fig:control}f, \cref{fig:qual}). \Cref{fig:dose} shows activity against $s$ for 80 held-out 8\,s windows given to \name{} as its own speech (speaking) or as the partner's (listening), with $s$ from 0 to 1 in steps of 0.1 for all regions, scored on the second 4\,s chunk (two seeds). Each step raises activity in 97.6--100\% of cases in every region and role, with slopes of 0.63--0.74 for the body and 0.30--0.46 for the face, and the generated median lies within the real 10th--90th percentile range at 52 of the 61 populated
body bins. Each region reads only its own $s$, so changing it leaves the other regions bit-identical. In two 120\,s multi-person sessions, the gap between $s=0.9$ and $s=0.1$ stays positive in at least 99\% of 4\,s cells.

\paragraph{Role.}
In \cref{fig:qual}, the speaker gestures with raised hands while the listener keeps its hands low, and raising $s$ increases motion in both roles. On the same speech (\cref{fig:dose}), the speaking and listening curves of the body differ by at most 0.04, so $s$ sets the same relative level in both roles. In physical units, speaking moves the upper body 1.25--2.06$\times$, the hands 1.30--1.76$\times$, the face 1.80--2.59$\times$, and the lower body 1.15--1.44$\times$ as much as listening at the same $s$, with disjoint 95\% intervals at all eleven levels (lower body: nine). At $s=0.5$, wrist speed is 0.138 vs.\ 0.075\,m/s and jaw speed 17.9 vs.\ 5.9$^\circ$/s.

\paragraph{Post-hoc amplification.}
Conditioning the generator outperforms amplifying generated motion afterward. Scaling each joint's log-rotation deviation from the span mean, in the motion of the model without activity input, by one factor per clip chosen to reach the activity \name{} reaches at $s=0.9$ gives an FD$_k$ 3.0--4.3$\times$ that of \name{} for the upper body, 1.3--1.4$\times$ for the hands, and 4.3--5.7$\times$ for the lower body, with 1.1--1.9$\times$ its interior jerk.

\subsection{Whole body and instructions}
\label{sec:exp_body}

\paragraph{Whole body.}
In rotation space, which also covers the fingers, \name{} with sampled activity has a lower FD$_k$ than MIBURI in all 14 region--source strata. For each benchmark in \cref{tab:audio2motion}, \name{} is trained or fine-tuned on its training split. On the TFHP talking-face benchmark~\cite{sun2024diffposetalk} (\cref{tab:audio2motion}, middle), the face expert fine-tuned on TFHP has lower lip error and mouth-opening distance than established talking-face models and ViBES (LVE 9.25 vs.\ 10.87--14.37\,mm); without fine-tuning, it reaches LVE 9.39, MOD 1.97, and FDD 6.86. On single-speaker BEAT2 (\cref{tab:audio2motion}, top), \name{} trained on BEAT2 alone and sampled at $s=0.5$ for the body and 0.6 for the hands has a lower FGD than EMAGE, LoM, and ViBES ($4.96\pm0.25$ over three seeds vs.\ 5.26--5.51), while dedicated co-speech models reach lower values.

\begin{table}[t]
\centering\footnotesize
\setlength{\tabcolsep}{3.2pt}
\begin{tabular}{@{}lccccc@{}}
\toprule
\emph{BEAT2 co-speech} & Online & Speaks & FGD$\downarrow$ & BC$\uparrow$ & Div$\uparrow$ \\
\midrule
EMAGE~\cite{liu24emage} & & & 5.512 & 7.724 & 13.06 \\
LoM~\cite{chen2025language} & & & 5.301 & 7.780 & 15.17 \\
ViBES~\cite{zhang2025vibes} & & \checkmark & 5.257 & \textbf{8.103} & 13.03 \\
GestureLSM~\cite{liu2025gesturelsm} & & & 4.247 & 7.290 & 13.76 \\
MECo~\cite{chen2025motion} & & & 3.401 & 7.346 & \textbf{15.30} \\
GestureFAR~\cite{liu2026gesturefar} & & & \textbf{3.08} & 7.41 & 13.24 \\
LiveGesture~\cite{saleem2026livegesture} & \checkmark & & 4.57 & 7.94 & 13.91 \\
StreamTalk~\cite{zhang2026streamtalk} & \checkmark & & 3.83 & 7.04 & 13.18 \\
\name{} & \checkmark & \checkmark & 4.96 & 7.53 & 13.70 \\
\midrule
\emph{TFHP talking face} & Online & Speaks & LVE$\downarrow$ & MOD$\downarrow$ & FDD$\downarrow$ \\
\midrule
CodeTalker$^\S$~\cite{xing2023codetalker} & & & 13.17 & 4.74 & 24.45 \\
UniTalker$^\S$~\cite{fan2024unitalker} & & & 14.37 & 3.24 & 24.58 \\
DiffPoseTalk~\cite{sun2024diffposetalk} & & & 11.01 & 2.55 & 37.68 \\
ARTalk~\cite{chu2025artalk} & \checkmark & & 11.67 & 2.46 & 20.77 \\
ViBES~\cite{zhang2025vibes} & & \checkmark & 10.87 & 2.29 & \textbf{6.05} \\
\name{} & \checkmark & \checkmark & \textbf{9.25} & \textbf{1.93} & 6.15 \\
\midrule
\emph{Converse3D requests} & Online & Speaks & R@1$_\mathrm{bal}\!\uparrow$ & R@1$_\mathrm{conv}\!\uparrow$ & FID$\downarrow$ \\
\midrule
MotionGPT~\cite{jiang2023motiongpt} & & & 0.288 & 0.452 & 262.2 \\
MoMask~\cite{guo2024momask} & & & 0.342 & 0.524 & 265.5 \\
ViBES~\cite{zhang2025vibes} & & \checkmark & 0.526 & 0.725 & 92.6 \\
\name{} & \checkmark & \checkmark & \textbf{0.537} & \textbf{0.964} & \textbf{88.0} \\
\bottomrule
\end{tabular}
\caption{\textbf{Gestures, faces, and moving on request.} BEAT2 (EMAGE protocol; FGD, BC $\times10^{-1}$), TFHP (LVE, MOD in mm; $^\S$not trained on TFHP), and Converse3D (R@1 balanced and on conversational turns). Speaks: also produces speech.}
\label{tab:audio2motion}
\end{table}

\paragraph{On request.}
Because the motion experts attend to the voice model, an instruction in its prompt guides the motion. Converse3D (\cref{tab:audio2motion}, bottom) mixes requests for specific motions (AMASS with HumanML3D descriptions) with conversational questions (BEAT2) in equal shares. The body experts are fine-tuned on it with the instruction given to the frozen voice model as text; besides the shared attention, the voice model's mean final-layer state over the question and its last prompt-token state enter the motion-token embeddings through a zero-initialized projection. Text is dropped for 20\% of training samples, and testing uses guidance scale 3 without activity input. The evaluator matches \name{}'s motion to the right question more often than ViBES's (balanced R-Precision@1 0.537 vs.\ 0.526), and on conversational turns nearly as often as real motion (0.964 vs.\ 1.000; ViBES 0.725), with the lowest FID.

\subsection{Ablations and robustness}
\label{sec:exp_ablation}

\begin{table}[t]
\centering\footnotesize
\setlength{\tabcolsep}{3.4pt}
\begin{tabular}{@{}lcccc@{}}
\toprule
& \multicolumn{2}{c}{Seam jerk ratio} & Interior & Realism \\
\cmidrule(lr){2-3}
Inference variant & chunk & turn & jerk & FD$_k$ \\
\midrule
\rowcolor{gray!15} Real motion (target) & 1.00 & 0.93 & 16.6 & -- \\
\name{} (20 steps, $w{=}1$) & 1.14 & 1.18 & 30.1 & 1.00$\times$ \\
\midrule
\multicolumn{5}{@{}l}{\emph{Remove a continuity mechanism}} \\
\quad no retained decoder prefix & 12.17 & 1.37 & 39.1 & 1.37$\times$ \\
\quad no motion history & 4.92 & 1.18 & 34.3 & 1.10$\times$ \\
\quad only the last two latents & 1.18 & 1.19 & 29.4 & 1.00$\times$ \\
\multicolumn{5}{@{}l}{\emph{Fewer sampling steps}} \\
\quad 10 Euler steps & 1.12 & 1.17 & 25.2 & 1.15$\times$ \\
\quad 5 Euler steps & 1.05 & 1.15 & 22.2 & 1.41$\times$ \\
\bottomrule
\end{tabular}
\caption{\textbf{What keeps chunked generation continuous} (upper body, $s{=}0.5$). Seam jerk: at boundaries and turns vs.\ elsewhere.}
\label{tab:ablation}
\end{table}

\paragraph{Continuity.}
\Cref{tab:ablation} ablates the mechanisms that keep chunked generation continuous. Without the retained decoder prefix, jerk at chunk boundaries rises tenfold and FD$_k$ by 1.37$\times$; without motion history, the boundary ratio rises to 4.92, while the last two latents suffice. With 5 instead of 20 Euler steps, FD$_k$ rises by 1.41$\times$.

\paragraph{Background speech.}
With multi-talker babble added to both input tracks down to 5\,dB SNR, below the 15--35\,dB used in training, FD$^{\text{BA}}_k$ changes by at most 0.15 and sync stays within the interval of clean input (\cref{tab:noise}).

\begin{table}[t]
\centering\footnotesize
\setlength{\tabcolsep}{3.6pt}
\begin{tabular}{@{}lccc@{}}
\toprule
& \multicolumn{2}{c}{FD$^{\text{BA}}_k\downarrow$} & \\
\cmidrule(lr){2-3}
Input & All & Listening & Sync$\uparrow$ \\
\midrule
Clean & 6.6 & 4.4 & 1.7 [0.3, 3.1] \\
20\,dB babble & 6.5 & 4.3 & 1.6 [0.2, 3.2] \\
10\,dB babble & 6.5 & 4.5 & 2.1 [0.6, 3.5] \\
5\,dB babble & 6.5 & 4.5 & 1.9 [0.4, 3.4] \\
\bottomrule
\end{tabular}
\caption{\textbf{Background speech} (upper body, no activity input, 534 spans, two seeds). FD: geometric mean over sources; sync with 95\% interval.}
\label{tab:noise}
\end{table}

\paragraph{VAE reconstruction.}
With the frozen VAEs, rotation errors are below one degree in every region and source, and the reconstruction FD$_k$ of the upper body on BEAT2 is 0.61, against 28.8 for generated motion (\cref{tab:vae}).

\begin{table}[t]
\centering\footnotesize
\setlength{\tabcolsep}{4pt}
\begin{tabular}{@{}lcc@{}}
\toprule
Region & Rotation error ($^\circ$) & Reconstruction FD$_k$ \\
\midrule
Upper body & 0.23--0.48 & 0.58--1.41 \\
Lower body (leg joints) & 0.16--0.24 & 0.13--1.21 \\
Hands (per hand) & 0.45--0.85 & 0.94--4.71 \\
Face (jaw) & 0.07 & 0.07 \\
\bottomrule
\end{tabular}
\caption{\textbf{VAE reconstruction} on the evaluation spans, range over sources; FD$_k$ in each region's own feature space. Face expression RMSE: 0.0075.}
\label{tab:vae}
\end{table}

\subsection{Deployment on humanoids}
\label{sec:exp_deploy}

\begin{table}[t]
\centering\footnotesize
\setlength{\tabcolsep}{3.5pt}
\begin{tabular}{@{}lccc@{}}
\toprule
& G1 & X2 & A2 (arms) \\
\midrule
\multicolumn{4}{@{}l}{\emph{Retargeting (GMR)}} \\
Wrist error, mean / median (cm) & 7.7 / 5.0 & 9.2 / 9.5 & 6.3 / 6.1 \\
Wrist speed, $s=0.9$ over $s=0.1$ & 4.6$\times$ & 4.7$\times$ & 6.3$\times$ \\
Boundary-to-interior jerk & 1.13 & 1.03 & 1.08 \\
Time per 4\,s chunk, mean / p95 (ms) & 141 / 284 & 276 / 308 & 76 / 88 \\
\midrule
\multicolumn{4}{@{}l}{\emph{Execution (tracking policy)}} \\
Wrist tracking error (cm) & 3.6 & 3.6 & -- \\
Wrist speed, $s=0.9$ over $s=0.1$ & 5.5$\times$ & 6.3$\times$ & -- \\
Boundary-to-interior jerk & 1.05 & 1.01 & -- \\
Median lag (ms) & 40 & 80 & -- \\
\bottomrule
\end{tabular}
\caption{\textbf{Humanoid deployment}, pooled over three held-out tracks and five activity levels. Wrist error: to GMR's scaled human target. The generated motion itself has a wrist-speed ratio of 5.4$\times$ and a jerk ratio of 1.07.}
\label{tab:robots}
\end{table}

\begin{figure}[t]
\centering
\includegraphics[width=\linewidth]{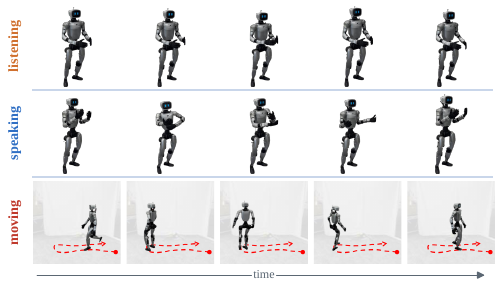}
\caption{\textbf{\name{} on a Unitree G1.} Listening, speaking, and, when told to walk and turn around, walking along the drawn path.}
\label{fig:g1}
\end{figure}

We retarget \name{}'s motion to the Unitree G1, the AgiBot X2, and the arms of the AgiBot A2 with GMR~\cite{araujo2025retargeting}, and execute it on the G1 and the X2 with the tracking policies that run on the real robots (\cref{tab:robots}); \cref{fig:g1} shows a G1 listening, speaking, and walking. The inputs are the three standing tracks of the held-out gallery (Embody3D dyadic, both participants, 90\,s; BEAT2, 50\,s) at $s\in\{0.1,0.3,0.5,0.7,0.9\}$, 19.1\,min per robot. GMR (daqp, damping 0.5, at most 10 iterations) holds the robot fingers neutral and runs single-threaded on an i9-14900KF CPU. The G1 runs the released SONIC policy~\cite{luo2025sonic}; the X2 runs a SONIC policy that we retrain with SuperMimic~\cite{liao2026supermimic}, which tracks the upper body while its standing planner controls the legs. Both policies run at 50\,Hz, and tracking is measured in simulation.

Robot wrists lie 6.3--9.2\,cm from GMR's scaled human targets on average (pelvis frame; A2: torso), a gap that combines differences in body proportions and joint limits with solver error. The activity control carries over: from $s=0.1$ to 0.9, wrist speed grows 4.6--6.3$\times$ after retargeting and 5.5--6.3$\times$ after tracking, vs.\ 5.4$\times$ in the generated motion. The policies track the wrists with an error of 3.6\,cm and a median lag of 40--80\,ms, and jerk at chunk boundaries stays close to jerk elsewhere (1.01--1.13; generated 1.07).

\paragraph{Latency.}
With speech generation enabled, the first chunk of a reply is ready 2.2\,s after the user's turn ends, excluding end-of-turn detection: 0.92\,s to generate 4\,s of speech, 0.54\,s to vocode it, and 0.72\,s for motion with one region per L40S GPU. On a robot, retargeting adds 76--276\,ms per chunk on average, and SONIC takes 0.15\,ms per step on an RTX 4090 GPU.

\section{Limitations and Conclusion}
\label{sec:conclusion}

\paragraph{Limitations and future work.}
Operating in 4\,s chunks limits listening responsiveness
and contributes to the 2.2\,s initial reply latency.
Because the four regional experts generate independently
given the shared speech, role, and clock, fine-grained
cross-region coupling (such as hand--face contact) is
not explicitly modeled. Our evaluation also relies on
objective kinematic, synchronization, and tracking
metrics rather than a perceptual user study. Shorter
chunks, lightweight cross-region attention, observing
the partner~\cite{dyaplex}, estimating the activity
level from video, and human perceptual evaluation are
natural extensions.

\paragraph{Conclusion.}
We presented \name{}, a whole-body conversational motion model built on a frozen voice language model. With role-routed speech, one-way shared attention, and an annotation-free activity control over block-causal latents, one model generates speaking and listening behavior whose type and amount can be directed, on avatars and humanoid robots alike.

\FloatBarrier
{
    \small
    \bibliographystyle{ieeenat_fullname}
    \bibliography{main}
}

\clearpage
\appendix

\begin{center}
    \Large\bfseries Appendix
\end{center}
\vspace{1em}

\input{sec/appendix}
\FloatBarrier

\end{document}

%% file: preamble.tex
\ifdefined\pdfsuppressptexinfo
\fi

\usepackage{cuted} %

\usepackage{currfile} %

\usepackage{caption} %

\usepackage{multirow}
\usepackage{pifont}

\usepackage{microtype}

%% file: sec/appendix.tex
\section{Implementation details}
\label{sec:impl}

\subsection{Regions and networks}
\label{sec:impl_arch}

\Cref{tab:regions} lists the four regions. Joints are parent-local SMPL-X rotations in 6D at 25\,fps, and missing features are masked in the loss.

\begin{table}[b]
\centering\footnotesize
\setlength{\tabcolsep}{3.2pt}
\begin{tabular}{@{}llcccc@{}}
\toprule
& & Input & Latent & VAE & Expert \\
Region & Content & dim. & dim. & params & params \\
\midrule
Face & jaw, 100 FLAME expressions & 106 & 64 & 9.6M & 183.9M \\
Upper & 13 joints, spine to wrists & 78 & 64 & 9.5M & 183.8M \\
Hands & 30 finger joints & 180 & 128 & 10.1M & 184.0M \\
Lower & 8 leg joints, pelvis, root vel. & 57 & 64 & 9.3M & 183.8M \\
\bottomrule
\end{tabular}
\caption{\textbf{Regions.} Each region has its own causal VAE ($4\times$ time compression) and motion expert. The lower body adds pelvis orientation (6) and root velocity (3).}
\label{tab:regions}
\end{table}

\paragraph{Causal VAEs.}
Each VAE (width 512) compresses time $4\times$ with two stages of a kernel-4 strided convolution and a residual block. The decoder mirrors it with nearest-neighbor upsampling and causal convolutions, so it is strictly causal in the latents (\cref{eq:cvae}); the encoder sees each completed block of four frames.

\paragraph{Motion experts.}
Each expert has 24 layers of width 512, feed-forward width 4096, and grouped-query attention with 8 query and 2 key--value heads of dimension 128, projected into the attention space of the voice model.

\paragraph{Voice model.}
The voice model (24 layers, width 1024, 491M parameters) is distilled from GLM-4-Voice-9B~\cite{zeng2024glm} with on-policy distillation~\cite{agarwal2024policy}, ending with multi-turn dialogue, and kept frozen.

\subsection{Training}
\label{sec:impl_training}

\paragraph{Motion experts.}
Each expert is trained from scratch for 50k updates with AdamW (learning rate $10^{-4}$ after 500 warm-up steps, no weight decay, gradient clipping at 1) on 8 windows of 4\,s per update, in bfloat16 on one L40S GPU per region (25--30\,h). The speech tokenizer, voice model, and VAEs stay frozen.

\paragraph{Condition dropout.}
The audio condition is dropped for 15\% of samples; except for instruction following, all results use $w=1$, i.e., no classifier-free guidance. The motion history is kept in full for 70\% of samples, cut to two latents for 25\%, and removed for 5\%. Flow noise levels follow $\sigma=\mathrm{sigmoid}(u)$ with $u\sim\mathcal{N}(0,1)$.

\paragraph{Sampling and augmentation.}
Sources are drawn with the probabilities in \cref{sec:data}. Augmentations are a shared audio--motion tempo change by a factor of 0.5--0.8 or 1.25--2 (after which activity and roles are measured again), crop shifts of up to $\pm2$\,s, gain, equalization, pitch shift, reverberation, additive noise at 15--35\,dB SNR, pose-deviation scaling, and left--right reflection.

\paragraph{VAEs.}
The VAEs are trained for 108k (face) to 188k (upper body) steps on 64-frame windows with a masked smooth-$L_1$ loss and a KL weight of $10^{-5}$, on the data in \cref{sec:cvae}.

\subsection{Activity level}
\label{sec:impl_activity}

\paragraph{Body.}
The raw score $E$ (\cref{eq:excursion}) uses the joints of the region (lower body: leg joints, without the root). The weight $w_j$ is the area-weighted second moment of the neutral SMPL-X surface that joint $j$ dominates in skinning, symmetrized between left and right, so $E$ has units of length. $E$ is computed in 4\,s cells, each centered on its own mean, and averaged per episode and role (speaking or non-speaking); the two hands are combined by their observed durations. With the training median $m$ and 99th percentile $h$ of that role (\cref{tab:anchors}), the score is mapped to
\begin{equation}
s=\begin{cases}
\tfrac12\,y/\bar m, & y\le\bar m,\\[2pt]
\tfrac12+\tfrac12\,(y-\bar m)/(\bar h-\bar m), & y>\bar m,
\end{cases}
\label{eq:s_map}
\end{equation}
with $y=\log(1+E)$, $\bar m=\log(1+m)$, and $\bar h=\log(1+h)$, clipped to $[0,1]$.

\paragraph{Face.}
The face score is the RMS speed of FLAME landmarks over five-frame lags, mapped the same way with its own anchors per role.

\paragraph{Input.}
The level enters as $2s-1$ with a bit marking it as observed (missing: 0, bit off).

\begin{table}[b]
\centering\footnotesize
\setlength{\tabcolsep}{5pt}
\begin{tabular}{@{}lcccc@{}}
\toprule
& \multicolumn{2}{c}{Speaking} & \multicolumn{2}{c}{Non-speaking} \\
\cmidrule(lr){2-3}\cmidrule(l){4-5}
Region & median & 99th pct. & median & 99th pct. \\
\midrule
Upper body (mm) & 18.6 & 34.1 & 10.3 & 31.8 \\
Lower body (mm) & 12.3 & 47.6 & 8.7 & 46.3 \\
Hands (mm) & 3.44 & 6.65 & 1.90 & 4.83 \\
Face (mm/s) & 10.4 & 18.5 & 2.92 & 14.6 \\
\bottomrule
\end{tabular}
\caption{\textbf{Activity anchors} from training episodes: $s=0.5$ at the median and $s=1$ at the 99th percentile (\cref{eq:s_map}).}
\label{tab:anchors}
\end{table}

\section{Evaluation protocol}
\label{sec:protocol}

\paragraph{Rotation-space Fr\'echet distances.}
Each complete 4\,s cell (100 frames) contributes the mean and standard deviation of each pose coordinate (FD$_g$; the first two rows of each local rotation matrix, or the 100 face expression coefficients) and of its frame-to-frame velocity (FD$_k$), standardized and projected to at most 64 PCA dimensions fitted on training data. Listening FD uses cells that are entirely \lst{}.

\paragraph{Cross-rig distance FD$^{\text{BA}}$.}
Each region is reduced to six bones (upper body: hip center to shoulder center, shoulder to shoulder, upper and lower arms; lower body: thighs, shanks, and feet) and each frame to their 15 pairwise cosines, which are invariant to global rotation, translation, and scale. Per cell, the mean and standard deviation of the cosines and their time derivatives are projected to at most 24 PCA dimensions. \Cref{tab:dyadic} reports the geometric mean over sources.

\paragraph{Sync.}
Motion speed at 25\,Hz (upper body: pelvis-relative wrist speed; hands: finger angular speed; lower body: joint speed; face: jaw angular and expression speed), minus its 4\,s moving average, is correlated with the standardized log-RMS envelope of the routed speech (40\,ms frames) over lags of $\pm0.48$\,s. The score is the maximum correlation with the span's own speech minus its mean over 20 speech tracks from other recordings of the same source, $\times100$.

\paragraph{Activity tracking.}
$R^2$ compares generated and real activity per episode and role, with episodes weighted by the inverse sampling fraction of their source; per-person error is the weighted mean absolute difference. Both are averaged over seeds. Because the baselines use other rigs, the per-person error in \cref{tab:dyadic} measures activity for all methods in a shared bone-angle space, an RMS excursion of the 15 cosines calibrated on training data.

\paragraph{Seams, uncertainty, and diversity.}
Jerk is the third finite difference of joint positions from forward kinematics; BJ and TJ divide the mean jerk within $\pm0.2$\,s of chunk boundaries and role switches by the mean jerk elsewhere. Intervals come from 500 bootstrap draws of recordings within each source. Diversity is the mean feature distance over 1{,}000 random pairs of cells from different episodes.